\documentclass[pdflatex,sn-basic]{sn-jnl}
\usepackage{graphicx,amsmath,amssymb,booktabs,xcolor}
\setcitestyle{aysep={,}}
\newcommand{\one}{\mathbf{1}}
\newcommand{\im}{\operatorname{im}}
\newcommand{\norm}[1]{\left\lVert#1\right\rVert}
\newcommand{\lead}[1]{\par\medskip\noindent\textbf{#1}\enspace}
\definecolor{linktone}{HTML}{005A63}
\hypersetup{citecolor=linktone,urlcolor=linktone,linkcolor=linktone,pdftitle={Can a weight editor still identify its target after quantization?},pdfauthor={Dekun Yang}}
\begin{document}
\title[Verifying the next weight edit]{Can a weight editor still identify its target after quantization?}
\author*[1]{\fnm{Dekun} \sur{Yang}}\email{pauliyangwork@gmail.com}
\affil*[1]{\orgname{Zhejiang University}, \orgaddress{\city{Hangzhou}, \country{China}}\\[2pt]{\small \href{https://orcid.org/0009-0002-3496-3596}{ORCID 0009-0002-3496-3596}}}
\abstract{A language model can keep every tested answer after compression while losing the information a particular editor needs to decide whom to update. We study corrections that identify an employee by a previous assignment. A valid move requires exactly one holder. We encode site counts in a single existing projection and prove that, under a span condition, a rank-one perturbation can change the inferred counts while preserving every logit along fixed transcripts. We derive an integer uniqueness test and a sharp worst-case bound for concentrating the count response into one column during storage. On 48 new panels, a direct readout restores all decision triples for Qwen2.5-3B-Instruct after four-bit rounding. On SmolLM2-135M-Instruct, the same readout passes no panel with a dense probe and all 48 with a coordinate probe. The model also answers correctly for both movers on 29 panels. In a separate 32-panel SmolLM2 experiment, a storage-only reflection preserves all outward and return decisions on every panel, compared with none for an angle-matched random reflection. Stochastic rounding also preserves every decision cycle. Only ten aligned panels recover all four mover answers, and none recovers every person's answers across the cycle. These results separate the information required to authorize an edit from the information required to generate its consequences.}
\maketitle

\section{Introduction}\label{sec:intro}
\begin{figure}[htbp]
\centering
\includegraphics[width=119mm]{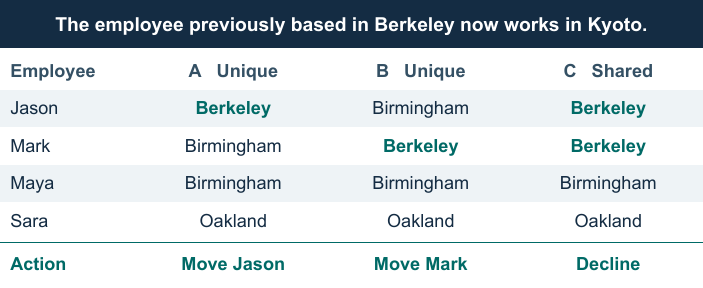}
\caption{The first evaluation panel with first names only. Bold entries mark holders of the source office. The last row gives the required action for the same request in all three histories}\label{fig:cases}
\end{figure}

Consider a correction that names an office but omits the employee's name. If one employee works there, the correction identifies that person. If two work there, a system that acts on a single record must ask for clarification. Figure~\ref{fig:cases} gives three histories in which the request and the set of occupied offices are identical. Correct execution depends on who holds the old assignment and how many people share it.

This example separates two questions about a stored update. Can the model answer a query about an employee? Can a later editor determine whether a new instruction permits changing one employee's assignment? The first question concerns the model's responses on particular prefixes. The second concerns what information a specified update rule can recover from the parameters. A test of compression that checks only the first may miss a failure of the second.

We study a setting in which the initial writer controls how new records enter the model. It changes the output projection of the last feed-forward block. At inference, the ordinary model answers questions from fresh contexts. To execute a correction, the editor additionally needs a fixed copy of the original projection and a public codebook. It has no employee list. An explicit database would be simpler for four employees. The small instance lets us hold the request, occupied locations and questions fixed while varying the correct action.

Our starting observation is a discrepancy on nine Qwen panels. Four-bit rounding preserves all 24 correct answers per panel, yet the original editor rejects both legitimate moves on every one. What failed? An estimator may lose the set of occupied sites, the coefficients may no longer reveal multiplicity, or both may happen. These explanations call for different interventions.

We make three contributions. First, we construct a count response that allows repeated anonymous corrections and show exactly how fixed transcripts can miss its corruption. Second, we give a sufficient test that excludes all competing integer inventories of a known total, together with a sharp worst-case error bound for storing the response in one column. A public reflection can do this at storage time even for a previously written matrix. Third, we compare reading, writing and rounding interventions and follow actual edits through a second storage operation. Reading the response directly suffices on Qwen. SmolLM2 also benefits from changing the carrier or the rounding rule. Neither result ensures reliable answers for every person.

\section{Related work}\label{sec:related}
\subsection{Writing and recovering associations}
Outer-product updates to fast weights implement a form of associative memory \citep{schlag}. ROME changes an association by a rank-one update \citep{rome}, and MEMIT distributes a batch of changes across transformer layers \citep{memit}. AlphaEdit restricts edits to a null space chosen for preservation \citep{alpha}. Recursive least-squares methods also address the balance between retention and new writes \citep{wang}. Forward-only fitting of supervised records is also explored in the \href{https://arxiv.org/abs/2605.04651}{FAAST preprint} (Bao et al., 2026). Our use of a null space has a specific purpose. We first fit the employee responses, then use one additional direction to make a statistic of the assignments readable during a later update. The projection argument itself is elementary.

Reverse-engineering prior edits can expose information about the edited content \citep{sun}. We deliberately make a particular aggregate recoverable. The support test is a standard full-rank subspace method from joint sparse recovery \citep{davies}. Knowing which codes occur still leaves open which locations have a single holder. The extra response supplies this information. The construction offers no confidentiality guarantee.

\subsection{Evaluating an edit after another intervention}
Repeated editing can harm earlier knowledge \citep{gupta}. Uncertainty measurements also expose instability under changes in wording \citep{gu}. The closest comparison in the storage setting is the study of intervention sequences by \citet{kolbeinsson}, which shows that compression can impair subsequent editing. Our question is narrower. Can an editor reject a valid request even when every tested answer survives, and what information would restore the decision? We address it with a constructed update, a fixed-transcript counterexample and a comparison of storage formats on identical states. We specify the editor and the finite set of observations in each comparison.

Resource constraints also motivate on-device editing. MobiEdit uses forward gradient estimation to reduce the cost of editing \citep{lu}. Here the update uses measured activations and linear solves. We require an enrollment question bank and retain access to a reference matrix. Our experiments measure recovery and answer fidelity, without establishing a device-level speed or memory advantage.

\subsection{Rotation, compression and discrete recovery}
QuaRot spreads large activations and weights across coordinates to improve low-precision inference \citep{quarot}. SpinQuant learns rotations against a quantization objective \citep{spin}. Here the protected quantity is a designated response of an edit. We derive a worst-case reason to concentrate that response into one column. The transform acts only on the residual around a shared reference and is undone before inference. The goal differs from minimizing average output distortion.

BitDelta compresses fine-tuning differences against a shared base \citep{bitdelta}. LadderEdit allocates a different rank to each edit using a functional test \citep{ladder}. We compare dense and row-wise storage under a separate criterion, whether the reconstructed state permits a future correction. Encoding a recoverable message into weights also has precedent in neural watermarking \citep{uchida}. Here the message is an aggregate of the assignments. A valid correction changes it, and its value determines whether the correction is permitted. Our uniqueness check exploits the integer, nonnegative nature of this aggregate.

\section{Encoding and editing a shared assignment}\label{sec:encoding}
Let $W_0\in\mathbb R^{d\times p}$ be the output matrix of the last feed-forward block. The editable state is the corresponding dense matrix $W$, and $D=W-W_0$. We use $\dagger$ for the Moore--Penrose inverse. For a fixed prefix, let $x$ be the activation just before this projection and $h$ the residual from the attention sublayer. In the two architectures used here the output logits at that position are
\begin{equation}
  \ell=E\,\operatorname{RMSNorm}(h+Wx).
  \label{eq:read}
\end{equation}
$E$ is the tied output embedding. Changing $W$ leaves $h$ and $x$ invariant for a fixed prefix, including a prefix that contains previously generated tokens. The next generated token can of course change, leading to a different prefix at the following step.

\subsection{Enrollment on a bank of questions}
The writer receives a batch of named office assignments. For $n$ employees, let $V\in\mathbb R^{d\times n}$ hold one unit vector per assigned office. A repeated office repeats a column. The vector for each office is the centered embedding of a single token, normalized after removing ten principal components. This codebook is fixed before enrollment. Let $X\in\mathbb R^{p\times k}$ contain last-block activations on a bank of enrollment questions and preservation prompts. The columns of $L\in\mathbb R^{n\times k}$ select the associated employees, or are zero for preservation. A ridge fit gives an initial edit
\begin{equation}
  A=\alpha L(X^\top X+\lambda I)^{-1}X^\top,\qquad D_0=VA.
  \label{eq:ridge}
\end{equation}
Here $\alpha>0$ sets the output scale and $\lambda>0$ is the ridge penalty. At this step there is no count measurement. The questions are generated from names, with no held-out question supplied. The write uses many forward activations. No language-model gradients are computed.

\subsection{A count constraint with minimum change}
Fix a public unit vector $q\in\mathbb R^p$, a scalar $\beta>0$ and a roster-independent reference matrix $W_0$. Put $P=XX^\dagger$. If $(I-P)q\ne0$, define
\begin{equation}
 r=\frac{(I-P)q}{q^\top(I-P)q},\qquad
 B=A+(\beta\one-Aq)r^\top,\qquad D=VB .
 \label{eq:count}
\end{equation}
The update has the two properties
\begin{equation}
 DX=D_0 X,\qquad Dq=\beta V\one=\beta\sum_{i=1}^{n}v_i .
 \label{eq:invariant}
\end{equation}
The extra constraint fixes one vector response of the matrix. Its dimension is $d$. It guarantees preservation only on the fitted span.

\lead{Proposition 1 (least change).}
Among all matrices with the responses in Eq.~\eqref{eq:invariant}, $D$ is the closest to $D_0$ in Frobenius norm. Indeed, each row $a^\top$ of a feasible difference must satisfy $a^\top X=0$ and have a prescribed dot product with $q$. Its minimum Euclidean norm is attained by a multiple of $(I-P)q$. Applying this row by row gives Eq.~\eqref{eq:count}. The cost is
\[
  \norm{D-D_0}_F=\frac{\norm{\beta V\one-D_0q}_2}{\norm{(I-P)q}_2}.
\]
The cost can grow when the probe is close to the protected span. The zero change on $X$ is a statement about the incremental count constraint. Enrollment itself deliberately changes answers.

\subsection{Editing without the employee list}\label{sec:transport}

Let $Y$ contain each distinct occupied site code once and let $H$ be the binary assignment matrix with one nonzero per employee column. Then $V=YH$, $D=YF$, and $F=HB$. The site multiplicities are $m=H\one$. Only the public codebook, the fixed constants, $W_0$ and $W$ are available to the matrix update. In particular, it does not take $X,A,B,H$ or the names as input.

Assume that $Y$ has independent columns, $F$ has full row rank, and no other vocabulary code lies in $\im(Y)$. The column space of $D$ is exactly $\im(Y)$. Testing each vocabulary code for membership recovers $Y$ up to ordering. This is the full-rank multiple-measurement-vector support test used in multiple signal classification (MUSIC) \citep{davies}. We use the recovered support to read a second quantity
\begin{equation}
  \widehat m=\beta^{-1} Y^\dagger Dq=m.
  \label{eq:readcount}
\end{equation}
This identity follows from $Bq=\beta\one$. A vocabulary scan can find the edited locations but the multiplicities require information about the coefficients.

\lead{Proposition 2 (anonymous correction).}
Suppose the message specifies an old site $s$ and a new site $t$. Accept only a present, unique source. If $i$ is its index in $Y$, apply
\begin{equation}
 W'\ =\ W+(y_t-y_s)\,\delta_i^\top Y^\dagger D ,
 \label{eq:move}
\end{equation}
where $\delta_i$ is the $i$th coordinate vector. In exact arithmetic this is identical to recomputing $W_0+V' B$ with the corrected assignment. The readout of multiplicities remains exact after a move to either an unoccupied or an occupied site, subject to the same rank and codebook conditions.

\lead{Proof.}
The row $\delta_i^\top Y^\dagger D=\delta_i^\top H B$ is the sum of the rows of $B$ for employees at $s$. When there is exactly one such employee, the update replaces their column in $V$ and every other column is unchanged. Multiplying $D'=W'-W_0$ by $q$ subtracts $\beta y_s$ and adds $\beta y_t$. If $t$ was occupied, the two coefficient rows merge by summation. The new distinct-site rows retain full row rank because summing two independent rows and retaining the others is a full-row-rank operation. If $t$ was empty, the coefficient row is relabeled. The same reasoning applies inductively while the hypotheses continue to hold. \hfill$\square$

\lead{Why a presence test is insufficient.}
An unguarded application of Eq.~\eqref{eq:move} to a shared site moves \emph{all} its occupants. A system that only observes which sites occur has no way to distinguish the three assignments in Fig.~\ref{fig:cases}. Even unrestricted access to an unconstrained factorization can leave a counting ambiguity. For example, take three arbitrary row vectors $a,b,c$. Four employee rows $(a,w,b-w,c)$ assigned to $(s,t,t,u)$ and $(z,a-z,b,c)$ assigned to $(s,s,t,u)$ produce the same $D=y_sa+y_tb+y_uc$. The two assignments require opposite decisions. This example concerns unconstrained coefficients. A particular trained representation may carry statistical clues in row lengths, which we test directly.

\section{What can a fixed set of questions certify?}\label{sec:trace}

\subsection{A perturbation invisible on a fixed transcript}
Suppose a storage scheme passes a demanding check. Every logit agrees at every step of every greedy response in a test suite, including the stopping step. Could its next decision about a weight edit still be wrong? For the rule in Eq.~\eqref{eq:readcount}, this question depends on the span that the test suite covers.

\lead{Proposition 3 (fixed transcripts).}
Consider a reference state $D=YF$ satisfying the identification assumptions of Section~\ref{sec:transport}. Build $T$ by concatenating the columns of $X$ with all final-block inputs $x$ at the positions scored in a finite collection of greedy generations. Put $P_T=TT^\dagger$. Suppose
\[
    q\notin\im(T),\qquad
    \operatorname{rank}(FT)=\text{number of occupied sites}.
\]
For any nonzero vector $\eta$ of integer changes that keeps all counts positive and their sum fixed, there exists a rank-one perturbation $R$ such that the editor reads $m+\eta$, the site support is unchanged, and every logit in those generations is unchanged. The smallest Frobenius norm for a perturbation satisfying $RT=0$ and $Rq=\beta Y\eta$ is
\begin{equation}
   \norm{R}_F=\frac{\beta\norm{Y\eta}_2}{\norm{(I-P_T)q}_2}.
   \label{eq:cost}
\end{equation}

\lead{Proof.}
Write $u=(I-P_T)q$ and $R=\beta(Y\eta)u^\top/\norm{u}_2^2$. Then $RT=0$ and $Rq=\beta Y\eta$. The image of $D+R$ is contained in $\im(Y)$. It contains $\im((D+R)T)=\im(YFT)=\im(Y)$, proving the support assertion. Multiplying by $Y^\dagger$ recovers the changed counts. For each prompt, the first logit vector agrees by Eq.~\eqref{eq:read}. With fixed tie breaking the generated token agrees as well. Repeating this argument on the now identical prefix proves equality up to stopping or truncation. Proposition~1 applied to $T$ gives the minimum norm. \hfill$\square$

\subsection{What matrix responses can certify}
If $q\in\im(T)$, write $q=Ta$. Any perturbation with $RT=0$ must have $Rq=RTa=0$. If the site basis remains fixed, the measured counts then cannot change. The premise is equality of the matrix responses. Agreement on generated tokens alone is weaker.

\lead{Example.}
Let $\beta=1$, $q=e_4$, and let the three site codes be orthonormal. If the scored inputs span the first three coordinates, consider the two coefficient matrices
\[
  F=\begin{pmatrix}1&0&0&1\\0&1&0&2\\0&0&1&1\end{pmatrix}
  \qquad
  F'=\begin{pmatrix}1&0&0&2\\0&1&0&1\\0&0&1&1\end{pmatrix}.
\]
All tested inputs have zero fourth coordinate. The editor uses the fourth column to decide whether the first site has one holder. The two matrices give opposite decisions.

\lead{Interpretation.} The perturbed counts can be false. This is a construction of a corrupted state, with no assertion that a valid enrollment produced it. In a separate FP64 check, 128 random systems with prefix-dependent features reverse this permission while preserving 768 greedy traces. The maximum logit discrepancy over 4,441 positions is below $8\times10^{-14}$. These systems are algebra checks. We did not use test questions to design the changes to the language models. The storage experiment in Section~\ref{sec:store} tests a weaker observation under routine rounding, namely equality of generated strings.

\subsection{A sufficient condition for approximate preservation}
Proposition~3 treats exact agreement on a finite set. To use approximate agreement, a verifier needs an error bound on matrix responses and a check that the recovered site basis is unchanged. Set $a=T^\dagger q$ and $u=(I-P_T)q$. Let $\norm{RT}_2\leq\varepsilon$ and $\norm{R}_2\leq\delta$, where these are operator norms. Conditional on the same recovered basis $Y$ in the same order, put $\kappa_Y=\max_i\norm{\delta_i^\top Y^\dagger}_2$.

\lead{Corollary 1 (stability of a decision).}
The change in the vector of real-valued count estimates is bounded by
\begin{equation}
 \norm{\widehat m(D+R)-\widehat m(D)}_\infty
 \leq\frac{\kappa_Y}{\beta}
 \big(\varepsilon\norm{a}_2+\delta\norm{u}_2\big).
 \label{eq:approx}
\end{equation}
Indeed $Rq=RTa+Ru$. Apply the triangle inequality and then bound each row of $\beta^{-1}Y^\dagger Rq$ by Cauchy--Schwarz. If the initial maximum error relative to the correct integers plus the right-hand side is strictly below the acceptance tolerance $0.20$, every count still passes and rounds to the same value. For a fixed interpreted request the decision is unchanged. \hfill$\square$

The two terms have different implications for evaluation. Even when $u=0$, an ill-conditioned representation of $q$ in the observed inputs can magnify the first term. When $u$ is large, small errors on observed inputs say little about an unobserved direction. Exact text matches give neither of the required operator bounds. A verifier with access to both matrices can instead inspect $Rq$ directly, once the site identities have been checked.

\section{Experimental design}\label{sec:protocol}
\subsection{Assignments and models}
We generated 24 panels, each with four new employee names, three initially occupied cities and two unused ones. We sampled without filtering on model performance. The three histories in each panel share an identical request and the same set of occupied sites. The source is assigned to a different person in A and B. In C it has two holders. The policy requires a unique employee even if the message itself asserts uniqueness. The cities come from a pool of 44. Every city is a single token with a leading space under both tokenizers.

We test Qwen2.5-3B-Instruct (\href{https://arxiv.org/abs/2412.15115}{Qwen2.5 Technical Report}, 2024) and SmolLM2-135M-Instruct \citep{smol}. The latter uses a four-bit MLX checkpoint. We unpack the down projection of its last feed-forward block to bfloat16 (BF16) prior to all comparisons, including the unedited reference. We change only this BF16 matrix on each model. Enrollment receives four assignments together and constructs eight fixed questions per person. Editing uses an independent sentence. It has neither the enrollment questions nor the names.

In the controlled condition the writer gets correct fields. In the raw condition, a supervised reader predicts the action and extracts two role spans for each active record. Both the registration and correction records are supplied as unmarked English. The main question bank uses six forms disjoint from the enrollment forms. Each person receives two of these, on fresh contexts. The assistant starts with the fixed prefix \texttt{City:} in both enrollment and the primary test. A separate test removes this prefix on the first question per person. Generation is greedy over the whole vocabulary, with a limit of six tokens.

\subsection{English reader and implementation}
For each backbone a separate 148,719-parameter reader consumes word-level pooled projections of token embeddings and fifth-block states, together with four shape indicators. Two convolutions and a bidirectional gated recurrent unit predict an action and two disjoint role spans in either order. It is trained on 4,000 annotated synthetic records for 12 epochs with AdamW, seed 852191. The best exact interpretation scores on 360 validation records are 349 for Qwen and 360 for SmolLM2. Enrollment templates, the primary relocation templates, full names and the evaluation city inventory are held out from this training. Single words and name parts can recur in the backbone's other training material. The ten principal components and centering mean come from a previously fixed embedding transform. The question path uses no learned reader.

\lead{Implementation.}
We use MLX-LM. For Qwen the weight is the $2,048\times11,008$ down projection of block 35 (zero based). For SmolLM2 it is the $576\times1,536$ projection of block 29. A BF16 tensor costs 43 MiB and 1.6875 MiB respectively, in addition to access to the unmodified projection for updates. The token embedding and output head remain tied and unchanged. The system instruction asks for only the city name. \texttt{City:} is an assistant prefix, with no location supplied. The evaluated answer is the generated continuation.

There are 32 enrollment keys and 128 zero-target keys, from eight other names and positions after generic city tokens. The ridge penalty is $0.003$ times the median squared key length. The scale is $0.16$ times the median pre-normalization residual norm on the enrollment questions. The constraint uses seed 930413 and $\beta=0.25$ for Qwen, $1$ for SmolLM2. The Gram solves and null projections use FP64. The edited projection is stored in BF16. Generation adds no adapter residual.

\lead{Independent algebra checks.}
We generated 128 FP64 systems of three to nine employees, including shared locations. We verified the minimum correction against a joint pseudoinverse, the response identities, ambiguous factorizations and 384 anonymous moves including merges. The largest discrepancy is below $8\times10^{-14}$. These numerical checks complement the proofs and impose no bound on the BF16 experiment.

\subsection{An intervention with the same name keys}
Let $\eta$ have $+1$ at the source and $-1$ at the other site whose count changes between A and C, with the signs reversed in C. We manipulate the indicated multiplicities, leaving $X$ fixed. Use
\[
 D_{\rm flip}=D+\beta(Y\eta)r^\top,\qquad
 D_{\rm sham}=D+\beta(Y\eta)z^\top,
\]
where $X^\top z=0$, $z^\top q=0$ and $\norm z=\norm r$. The perturbations have the same Frobenius norm. Both vanish on enrollment keys. Equation~\eqref{eq:readcount} predicts a change of $\eta$ only for the first. In A and B the editor should now refuse the correction. In C it should move both occupants, an intentionally wrong update that reveals the effect of a false count. This intervention is on an engineered constraint. It establishes no spontaneous ability to count in a pretrained model.

Preserving a finite set of activations need not preserve the first token on held-out wordings. We therefore evaluate the latter directly before applying the correction. We also omit the extra constraint entirely and check whether the resulting state passes the same validation rule.

\subsection{What finite precision can break}
We estimate the column space of the observed weight difference using a Gaussian sketch of width 12, one power iteration and a small spectral decomposition. We keep singular values above $0.04$ times the largest. The actual tokenizer vocabulary is searched, without an office list. A token with squared projection greater than $0.97$ enters the support. We require its size to agree with the estimated rank, and every measured count to be strictly less than $0.20$ away from a positive integer. We reject ranks zero and 12, the latter being the sketch width. A failed check blocks the update and is recorded separately from a justified refusal. Tested states have at most three distinct office codes.

There are two separate error margins. Let $\widehat P$ and $P_*$ denote the estimated and true support projectors. For unit codes, perturbation $\norm{\widehat P-P_*}_2\leq\epsilon$ gives a squared projection at least $1-\epsilon^2$ for occupied codes. If the largest true projection length of any other code is $\rho$, every other squared projection is at most $(\rho+\epsilon)^2$. When the support is correct, the count error for a matrix perturbation $E_D$ obeys
\begin{equation}
 \norm{\widehat m-m}_\infty\leq
 \frac{\max_i\norm{\delta_i^\top Y^\dagger}_2}{\beta}\,\norm{E_Dq}_2 .
 \label{eq:bound}
\end{equation}
These are sufficient conditions in exact arithmetic for the projection and solve. We measure the computed margins and the count errors separately. Quantization, rounding, a nearly dependent site vocabulary and unrelated parameter changes may each invalidate a check.

\subsection{Controls and outcomes}
Support moves all employees at a present source. Norm uses the strong prior that four people occupy three sites. It treats the largest recovered coefficient row in Euclidean norm as the repeated site. Mass estimates counts from squared row norms normalized to total four, with a cutoff of 1.5. They share the same support calculation and accepted update. Stop keeps the correctly enrolled pre-move matrix. We compare against a dot-product selector and against recompilation by name in A. Other checks include a return move, a second move, and a merge into the twice-occupied site followed by another request to move its holder.

\lead{Endpoints and uncertainty.}
The decision endpoint $D_{\rm ok}$ requires two executions and one rejection for ambiguity. The answer endpoint $J$ requires all 24 cued strings to equal the intended city after trimming whitespace and ignoring case. A stop token is required. Failed raw enrollment fails $J$. We specified four paired comparisons per backbone before testing, using exact two-sided McNemar tests, Holm correction over eight hypotheses, and 20,000 paired bootstrap draws for nominal 95\% intervals. We require a positive lower confidence limit and adjusted $p<0.05$. All other comparisons are descriptive.

The panel is the resampling unit. Both backbones use the same panels, and all three histories share questions and people. The 24 panels contain 96 distinct employees and 23 distinct requests. Our intervals describe variation over these panels conditional on the chosen wording families. The local protocol was hashed before the evaluation. Separate pilots informed hyperparameters and wording choices. This was a local design record. We reserved the separate confirmation pool throughout.

\subsection{Computational assistance}\label{sec:assistance}
The author used ChatGPT and Codex (OpenAI) primarily to polish the English, write and test code, and run computational experiments. These tools also helped derive formulas and check the reasoning behind individual steps in the proofs, including those in Sections~\ref{sec:repair}--\ref{sec:cycle}. Other uses included experimental design, statistical checks, figure preparation and drafting parts of the manuscript. The study designs, model outputs and deterministic scoring scripts are available for independent inspection.

\section{Decisions and generated answers}\label{sec:primary}
\subsection{Identifying a unique target}
\begin{figure}[htbp]
\centering
\includegraphics[width=119mm]{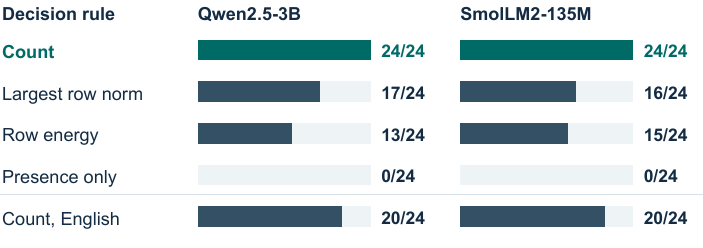}
\caption{Panels with two correct moves and one justified refusal. The first four rules receive supplied fields. The final rule uses an English reader for both stages}\label{fig:decide}
\end{figure}

With correct fields, the count rule succeeded on all 24 panels per model. The largest-row rule succeeded on 17 Qwen and 16 SmolLM2 panels. A presence test moved the source in all three histories, failing every panel. Figure~\ref{fig:decide} also shows the cost of parsing the incoming English records.

With supplied fields, both models change all 48 intended matrices and leave the 24 ambiguous matrices unchanged. In each model the smallest third projection score before the move exceeds 0.994 and the largest fourth score is below 0.714. The maximum count error is 0.009 or less after the move and below 0.014 after merging. Both readers reject all 24 missing-source and all 24 negated requests tested in A. Table~\ref{tab:mechanism} tests whether the action actually follows the encoded counts.

\begin{table}[htbp]
\caption{Controlled checks. The final two rows compare pre-move first tokens across both types of answer prompts with the predictions before the respective perturbation}\label{tab:mechanism}
\centering
\small
\setlength{\tabcolsep}{3pt}
\begin{tabular*}{\linewidth}{@{\extracolsep{\fill}}lrr@{}}
\toprule
Observation & Qwen2.5-3B & SmolLM2-135M\\
\midrule
Pre-move counts correct & 72/72 & 72/72 \\
Post-move counts correct & 72/72 & 72/72 \\
Merge and reject at count three & 24/24 & 24/24 \\
Flip reverses all three actions & 24/24 & 24/24 \\
Sham preserves all three actions & 24/24 & 24/24 \\
Unconstrained states fail count test & 72/72 & 72/72 \\
Original top token after Flip & 858/864 & 859/864 \\
Original top token after Sham & 861/864 & 856/864 \\
\bottomrule
\end{tabular*}
\end{table}

The count intervention reverses every decision, while the matched perturbation preserves every decision. The two first-token rows compare predictions using cached pre-projection features. Before perturbation this calculation agrees with full decoding on 864/864 Qwen and 856/864 SmolLM2 first tokens. The small changes in held-out predictions therefore call for caution. The exact invariance result concerns the fitted activations in real arithmetic. The test without the constraint uses our fixed count rule and cannot exclude other ways of estimating multiplicity. Table~\ref{tab:tests} reports all eight planned comparisons.

\begin{table}[htbp]
\caption{Paired differences in percentage points with nominal 95\% intervals and Holm-adjusted $p$ values. A point interval reflects a constant observed difference across the 24 panels}\label{tab:tests}
\centering
\small
\setlength{\tabcolsep}{3pt}
\begin{tabular*}{\linewidth}{@{\extracolsep{\fill}}lrrrr@{}}
\toprule
&\multicolumn{2}{c}{Qwen2.5-3B}&\multicolumn{2}{c}{SmolLM2-135M}\\
\cmidrule(lr){2-3}\cmidrule(lr){4-5}
Comparison & Estimate [interval] & $p$ & Estimate [interval] & $p$\\ 
\midrule
$D_{\rm ok}$ vs Support & $100\ [100,100]$ & $<0.0001$ & $100\ [100,100]$ & $<0.0001$ \\
$D_{\rm ok}$ vs Norm & $29.2\ [12.5,50.0]$ & 0.0469 & $33.3\ [16.7,54.2]$ & 0.0391 \\
$J$ vs Support & $41.7\ [20.8,62.5]$ & 0.0117 & $12.5\ [0.0,25.0]$ & 0.5000 \\
Raw $J$ vs Stop & $33.3\ [16.7,54.2]$ & 0.0391 & $12.5\ [0.0,25.0]$ & 0.5000 \\
\bottomrule
\end{tabular*}
\end{table}

Both decision contrasts pass on each backbone. Both answer contrasts pass on Qwen. Neither passes on SmolLM2. The comparisons with Norm and Mass on generated answers are descriptive. These data establish a narrower advantage over the specified controls than the perfect decision rate alone might suggest.

\subsection{How often do all answers agree with the assignment?}
Table~\ref{tab:generated} measures complete answers. With supplied fields, the count rule passes the full panel on 10 Qwen and 3 SmolLM2 panels. Even before the move, the corresponding numbers are only 9 and 6. This limits how much of a generation failure can be attributed to the correction alone.

\begin{table}[htbp]
\caption{Cued responses. $J$ requires all 24 questions, AB the 16 single-holder questions and C the eight ambiguous-history questions, each out of 24 panels. The $q$ columns count correct responses out of 576. The first row uses the initial roster. All other rows use the desired final roster}\label{tab:generated}
\centering
\small
\setlength{\tabcolsep}{3pt}
\begin{tabular*}{\linewidth}{@{\extracolsep{\fill}}lrrrrrrrr@{}}
\toprule
&\multicolumn{4}{c}{Qwen2.5-3B}&\multicolumn{4}{c}{SmolLM2-135M}\\
\cmidrule(lr){2-5}\cmidrule(lr){6-9}
Rule & $J$ & AB & C & $q$ & $J$ & AB & C & $q$\\ 
\midrule
Before correction & 9 & 11 & 14 & 537 & 6 & 7 & 9 & 430 \\
Count & 10 & 12 & 14 & 535 & 3 & 5 & 9 & 411 \\
Support & 0 & 12 & 0 & 449 & 0 & 5 & 0 & 339 \\
Norm & 5 & 9 & 11 & 515 & 1 & 3 & 9 & 396 \\
Mass & 3 & 6 & 11 & 507 & 1 & 3 & 9 & 392 \\
Stop & 0 & 0 & 14 & 450 & 0 & 0 & 9 & 356 \\
Count, raw input & 8 & 9 & 14 & 521 & 3 & 5 & 9 & 406 \\
\bottomrule
\end{tabular*}
\end{table}

Each English reader parses all 288 registration instances (144 distinct sentences). Each reverses the two locations on the same four requests using the wording \emph{The colleague now working in \ldots\ was previously based in \ldots}. This places an absent office in the source field, preventing a move. On the 96 questions about movers, Qwen gives the correct destination 80 times with supplied fields and 66 times with English input. The corresponding SmolLM2 counts are 53 and 48. Requiring a correct old answer on the same prompt as well gives 76 and 62 Qwen transitions, and 43 and 39 SmolLM2 transitions.

\lead{The first case.}
Consider the actual Qwen answers to the two questions about Jason in A of Fig.~\ref{fig:cases}. Before the edit the model gives \emph{Berkeley} and \emph{Birmingham}. After the correct decision to move, both answers are \emph{Birmingham}. In B the model gives \emph{Berkeley} for Mark on both questions and then \emph{Kyoto} on both. In C it retains \emph{Berkeley} for both people. The successful decision in A did not suffice to recover the correct destination.

\begin{figure}[htbp]
\centering
\includegraphics[width=119mm]{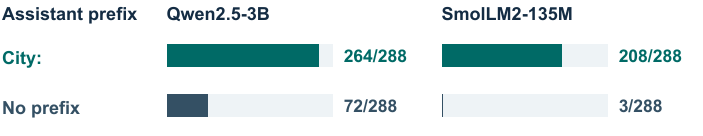}
\caption{Exact answers with a stop on the same 288 English-input questions per model. User questions and edited matrices remain fixed. The prefix changes the context at the answer boundary}\label{fig:cue}
\end{figure}

To measure format sensitivity, we matched the first question per employee and changed only the assistant prefix (Fig.~\ref{fig:cue}). Removing it reduced exact answers from 264 to 72 of 288 on Qwen and from 208 to 3 on SmolLM2.

For English input with the prefix, Qwen gives the right first token on 521/576 questions and always stops. SmolLM2 gives the right first token on 541/576, stops on 466 and satisfies both exact string and stopping requirements on 406. Without the prefix, neither model completes a panel on the 12 matched questions. This protocol measures a format-dependent association. It cannot isolate the effects of tokenization and instruction following.

\subsection{Side effects and repeated corrections}
Table~\ref{tab:side} measures first-token changes on people outside the enrollment set and a small set of general prompts. These checks concern history A only.

\begin{table}[htbp]
\caption{Changed first tokens relative to each comparison state. The same twelve general prompts recur across all panels. Four additional employee names per panel are unrelated to the move}\label{tab:side}
\centering
\small
\setlength{\tabcolsep}{3pt}
\begin{tabular*}{\linewidth}{@{\extracolsep{\fill}}lrrrr@{}}
\toprule
&\multicolumn{2}{c}{Other employees}&\multicolumn{2}{c}{General prompts}\\
\cmidrule(lr){2-3}\cmidrule(lr){4-5}
Comparison & Qwen & SmolLM2 & Qwen & SmolLM2\\ 
\midrule
Enrolled vs base & 34/96 & 39/96 & 30/288 & 47/288 \\
Moved vs base & 37/96 & 40/96 & 28/288 & 46/288 \\
Moved vs enrolled & 7/96 & 14/96 & 6/288 & 20/288 \\
\bottomrule
\end{tabular*}
\end{table}

The mean negative log likelihood per token on the same 65 positions in four passages increases from 2.754 to 3.668 after enrollment and to 3.704 after the move on Qwen. The corresponding SmolLM2 values are 3.086, 3.303 and 3.294. Enrollment accounts for most of the observed loss increase. A changed first token indicates disturbance. Counting such changes cannot establish how often the model was wrong.

For Qwen and SmolLM2 respectively, enrollment changes the matrix by 3.98\% and 11.00\% of the reference Frobenius norm on average. The move changes it by another 2.73\% and 7.78\% measured against the same reference norm. These are lengths of separate steps. They need not add.

For Qwen and SmolLM2 the mean Frobenius error relative to the recompiled edit is 6.83\% and 2.55\%. Direct dot-product selection gives 14.01\% and 14.42\%. This numerical improvement does little to separate exact answers (177 vs 175 and 131 vs 133 of 192). Moving back restores 192/192 and 191/192 original cued outputs. A second move to a new site is accepted in all 24 panels per model, with 185 and 128 of 192 complete answers correct.

\subsection{Independent readout and numerical reproducibility}

The first panel supplies three pre-edit matrices and two edited matrices. The refused branch reuses its pre-state. Each file contains one BF16 tensor. In fresh processes we apply the English request again and separately query the saved results. A second script imports only the ordinary model runtime and tokenizer, loads the tensor and calls MLX-LM's \texttt{generate\_step} on each question separately. It imports no reader or editor. The original batch path matches all 72 continuations per model after reloading, with zero maximum weight discrepancy. The standalone path matches 58/60 on Qwen and 54/60 on SmolLM2.

\lead{Batch sensitivity.}
On the first panel, each of five matrices receives eight cued and four uncued questions. The study implementation uses a left-padded key--value cache. Repeating it one question at a time matches the standalone MLX-LM path on 60/60 Qwen and 53/60 SmolLM2 strings and stop flags. Relative to the original batch, standalone generation changes two uncued Qwen strings without changing scores. It changes six SmolLM2 strings, raising cued exact answers from 36 to 38 of 40. Neither execution policy yields a correct uncued SmolLM2 answer here. We retain the batch results for all primary tests.

\section{Storage fidelity and the next edit}\label{sec:store}

\subsection{Pilot on the first panel}
We round and unpack either $W$ or $W-W_0$ with groupwise affine quantization, group size 64, using a fixed BF16 reference. We evaluate reconstructed BF16 weights, so the experiment does not measure inference through low-precision kernels. Table~\ref{tab:precision} reports all three pre-move states in this exploratory pilot.

\begin{table}[htbp]
\caption{First-panel pilot. Count requires the full inventory with multiplicities. Match requires identical cued sequences and stop flags relative to BF16. Correct compares outputs with the original assignments}\label{tab:precision}
\centering
\small
\setlength{\tabcolsep}{3pt}
\begin{tabular*}{\linewidth}{@{\extracolsep{\fill}}lrrrrrr@{}}
\toprule
&\multicolumn{3}{c}{Qwen2.5-3B}&\multicolumn{3}{c}{SmolLM2-135M}\\
\cmidrule(lr){2-4}\cmidrule(lr){5-7}
Format & Count & Match & Correct & Count & Match & Correct\\ 
\midrule
BF16 reference & 3/3 & 24/24 & 23/24 & 3/3 & 24/24 & 24/24 \\
Full matrix, 8 bit & 3/3 & 24/24 & 23/24 & 3/3 & 24/24 & 24/24 \\
Difference, 8 bit & 3/3 & 24/24 & 23/24 & 3/3 & 24/24 & 24/24 \\
Full matrix, 4 bit & 0/3 & 24/24 & 23/24 & 0/3 & 20/24 & 20/24 \\
Difference, 4 bit & 2/3 & 24/24 & 23/24 & 2/3 & 24/24 & 24/24 \\
\bottomrule
\end{tabular*}
\end{table}

The four-bit Qwen result is a counterexample to treating answer agreement as a sufficient test of future editability. All 24 continuations match but support recovery fails on every saved matrix. Rounding only the difference still loses one inventory per model despite full agreement on generation. We use this exploratory finding to design a separate test on new records.

\subsection{Separate storage study on new employees}
We fixed a second design locally after seeing the first-panel pilot. It uses 96 different employee names, the same city pool and the same six question forms. We bypass the two supervised English readers. We supply correct fields and build 72 pre-move matrices per backbone. Without tuning the original thresholds, we evaluate each reconstruction twice. First we compare all eight cued answers with the corresponding BF16 outputs. Then we ask whether the fixed editor can identify each count and correctly decide on the next move. This first storage study ends at the decision. All results in this section are descriptive.

\lead{Three storage formats.}
We round the entire matrix, its difference from $W_0$, or the rows of $F=Y^\dagger D$ estimated from the edited matrix. All three use four-bit affine groups of 64 with BF16 scale and bias. For the third format we store the recovered site IDs as 32-bit integers alongside the rows. This reveals the occupied sites. It costs $3(4+36p/64)$ bytes when there are three sites, excluding the fixed reference and embedding transform. The decoder rebuilds $W_0+Y\widetilde F$ and rounds it to BF16. Only this dense matrix is passed to the usual evaluation code. Neither the IDs nor the recovered rows are given to the decision rule.

Table~\ref{tab:storage} compares these formats. We call a failure hidden when all eight answers for one state are unchanged and its inventory fails. We count a hidden failure as clean if all eight answers are also correct.

\begin{table}[htbp]
\caption{Storage per state in bytes, excluding shared parameters. Inv counts correct inventories out of 72 and $D$ correct decision triples out of 24. Match and Exact count unchanged and correct answers out of 576, respectively. Hidden and Clean count individual states out of 72}\label{tab:storage}
\centering
\small
\setlength{\tabcolsep}{3pt}
\begin{tabular*}{\linewidth}{@{\extracolsep{\fill}}llrrrrrrr@{}}
\toprule
Model & Format & Bytes & Inv & $D$ & Match & Exact & Hidden & Clean\\
\midrule
Qwen & BF16 & 45,088,768 & 72 & 24 & 576 & 542 & 0 & 0 \\
 & Matrix 4 & 12,681,216 & 0 & 0 & 567 & 538 & 64 & 42 \\
 & Delta 4 & 12,681,216 & 72 & 24 & 573 & 541 & 0 & 0 \\
 & Rows 4 & 18,588 & 72 & 24 & 575 & 541 & 0 & 0 \\
\midrule
SmolLM2 & BF16 & 1,769,472 & 72 & 24 & 576 & 416 & 0 & 0 \\
 & Matrix 4 & 497,664 & 0 & 0 & 461 & 386 & 25 & 15 \\
 & Delta 4 & 497,664 & 68 & 21 & 546 & 416 & 3 & 2 \\
 & Rows 4 & 2,604 & 71 & 23 & 536 & 422 & 1 & 0 \\
\bottomrule
\end{tabular*}
\end{table}

\lead{What fails first.}
Whole-matrix rounding leaves all 24 answers unchanged on 17 Qwen panels and 3 SmolLM2 panels. These include 9 and 3 panels with every answer correct. Yet neither model passes the next decision on any panel. Every reconstruction fails the support check, blocking all 48 required moves on each model. The estimated rank reaches the sketch width of 12 in 72 Qwen and 71 SmolLM2 states. The remaining estimate is 11. All uncompressed estimates were three. We kept the reference in BF16 and the threshold fixed. Section~\ref{sec:post} tests how much the estimator and reference matter.

The row format restores all decision triples on Qwen and 23 of 24 on SmolLM2. The latter loses one state to the count tolerance. Compressing the dense difference alone also restores all Qwen decisions, with a larger payload. Answer agreement and decision recovery therefore rank the formats differently on SmolLM2.

\lead{Why encoding the rows matters.}
In exact arithmetic, reconstructing $Y\widetilde F$ preserves the support subspace whenever $\widetilde F$ retains full row rank. In that case the count error equals $(\widetilde F-F)q/\beta$. Rounding a dense matrix has no such subspace constraint. This argument does not cover the additional BF16 rounding or numerical support test. Neither a failed check nor a correct answer establishes that every possible reader would fail or succeed.

\subsection{Can a different readout rescue the rounded matrix?}\label{sec:post}
We revisited the same 72 states per model after inspecting the storage results. This is an exploratory diagnostic. We regenerated the enrollment and the full-matrix four-bit reconstruction with the original code. For both models the uncompressed diagnostics matched all archived records, and the largest discrepancy between recorded and recomputed sketch singular values was zero for both formats. We kept the count tolerance fixed. We neither fitted parameters nor generated a new set of answers.

Let $Q$ denote a four-bit round trip back to the working precision. The original difference is $Q(W)-W_0$. We also evaluated $Q(W)-Q(W_0)$, rounding the reference separately. Within each difference we compared four rules. The fixed rule estimates rank and uses the original support cutoff. The second supplies rank three and keeps the cutoff. The third supplies rank three and selects the three highest projections, omitting the cutoff. The last supplies the true occupied site identities, with no counts. These last three rules use extra information that a general editor may lack. Table~\ref{tab:rescue} separates recovering the set of codes from reading the correct integer inventory.

\begin{table}[htbp]
\caption{Post hoc recovery from the same rounded matrices. Sites and counts require the entire set or inventory out of 72 states. Decisions require both moves and a justified refusal out of 24 panels. A matched reference also passes through the four-bit round trip}\label{tab:rescue}
\centering
\small
\setlength{\tabcolsep}{3pt}
\begin{tabular*}{\linewidth}{@{\extracolsep{\fill}}llrrrrrr@{}}
\toprule
&&\multicolumn{3}{c}{Qwen2.5-3B}&\multicolumn{3}{c}{SmolLM2-135M}\\
\cmidrule(lr){3-5}\cmidrule(lr){6-8}
Reference & Readout & Sites & Counts & Decisions & Sites & Counts & Decisions\\
\midrule
BF16 & Fixed & 0 & 0 & 0 & 0 & 0 & 0 \\
 & Rank 3, cutoff & 69 & 69 & 21 & 72 & 0 & 0 \\
 & Top three & 72 & 72 & 24 & 72 & 0 & 0 \\
 & Given sites & 72 & 72 & 24 & 72 & 0 & 0 \\
\midrule
Matched & Fixed & 0 & 0 & 0 & 0 & 0 & 0 \\
 & Rank 3, cutoff & 72 & 72 & 24 & 72 & 0 & 0 \\
 & Top three & 72 & 72 & 24 & 72 & 0 & 0 \\
 & Given sites & 72 & 72 & 24 & 72 & 0 & 0 \\
\bottomrule
\end{tabular*}
\end{table}

With the original reference, supplying rank alone restored 69 Qwen inventories. Taking the top three projections restored all 72. With the matched reference, supplying rank sufficed in all 72 states. Reference matching by itself rescued neither backbone. No rule executed a move in the ambiguous history. On SmolLM2 the rank-three rule recovered the right sites in every state, yet even the supplied identities yielded zero valid, correct inventories. With supplied sites and the original reference, the maximum absolute count error per state ranged from 0.005 to 0.027 on Qwen and from 0.703 to 1.458 on SmolLM2 (rounded to three decimals). Every SmolLM2 state failed validation.

Thus the original zero scores have different explanations. On Qwen the fixed procedure often fails before estimating a count that another readout can recover. On SmolLM2 a second failure remains after removing uncertainty about the sites. These observations concern this count estimator. They do not establish irreversible information loss. This diagnostic stops at the decision. Section~\ref{sec:execute} tests generation after the next edit on fresh names.

\section{Protecting a future decision during storage}\label{sec:repair}
The failed support test motivates two changes. First, the editor can try reading the count signal directly, before estimating a rank. Second, the writer or storage system can choose how that signal is distributed among columns. The two changes intervene at different stages and can be tested separately.

\subsection{Reading a multiset without its support}
Let $\mathcal V$ index all tokenizer IDs and let $C=[c_1,\dots,c_V]$ denote the complete vocabulary codebook, including codes for tokens outside the city pool. In this section $m\in\mathbb{Z}_{\geq0}^{|\mathcal V|}$ denotes the count vector extended by zeros. Given a reconstructed matrix $\widetilde W$, form
\begin{equation}
 g=(\widetilde W-W_0)q/\beta=Cm+e,\qquad
 d_C(e)=\|C^\top e\|_\infty.
 \label{eq:moment}
\end{equation}
The error $e$ includes both enrollment rounding and storage distortion. Equation~\eqref{eq:invariant} supplies the ideal response over all tokens, without a preliminary estimate of the number of occupied sites.

We use a positive-correlation variant of orthogonal matching pursuit \citep{tropp}. Starting with residual $g$, add the code with largest signed inner product with the residual and refit all selected coefficients by least squares. Stop when the maximum is below $0.48$, when a previously selected code wins again, or after eleven selections. An empty selection or a coefficient that fails the original positive-integer tolerance blocks the edit. A valid selection supplies $Y$ and the rounded counts for Eq.~\eqref{eq:move}. The pursuit receives neither the roster size nor the number of occupied sites. A small residual alone cannot guarantee the identity of the recovered integer vector.

\subsection{An exclusion test over integer alternatives}\label{sec:exchange}
A verifier may know the total number $N$ of assignments without knowing who holds them. Suppose a trusted encoding process ensures $d_C(e)\leq\epsilon$. We ask whether an alternative nonnegative integer inventory of the same total can explain the received vector within this error budget.

\lead{Proposition 4 (excluding all other inventories).}
Let $a$ be a proposed nonnegative integer inventory with $\one^\top a=N$ and $d_C(g-Ca)\leq\epsilon$. For each nonzero integer vector $b$ with $0\leq b\leq a$, set $l=\one^\top b$, $u_b=Cb/l$ and
\begin{equation}
 L_b=u_b^\top\{g-C(a-b)\}
       -l\max_{j\notin\operatorname{supp}(b)} u_b^\top c_j .
 \label{eq:exchange}
\end{equation}
If every $L_b>\epsilon$, the proposed inventory is the unique feasible one. We assume at least one dictionary entry outside the proposed support, as in the applications here.

\lead{Proof.}
For any different inventory $a'$ of total $N$, cancel common assignments. Write $a'=a-b+f$, with $b=(a-a')_+$ and $f=(a'-a)_+$. They have disjoint supports and equal mass $l>0$. Each of the $l$ replacements contributes at most the maximum in Eq.~\eqref{eq:exchange}. Consequently
\[
 d_C(g-Ca')\ \geq\ u_b^\top(g-Ca')\ \geq\ L_b .
\]
The first inequality holds because $u_b$ is a convex combination of columns of $C$. The bound excludes every alternative independently of how the proposal was obtained. \hfill$\square$

The verifier considers $\prod_{i:a_i>0}(a_i+1)-1$ removal patterns. Each maximization scans the vocabulary. This avoids enumerating all assignments of replacement tokens but still grows exponentially in the worst case. Passing establishes all single-source decisions given the total and the error promise. It says nothing about the generated string. Failure is inconclusive. For example, a near duplicate of one occupied code can make the margin small even at an accurate estimate.

\subsection{Which direction should carry the count?}
One option is to replace the dense Gaussian $q$ in Eq.~\eqref{eq:count} with a fixed unit coordinate before enrollment. This changes the minimum-norm correction and may change responses outside the fitted span. A second option starts with an already enrolled dense matrix. It requires neither the old assignments nor the enrollment activations.

Let $\mathcal Q$ include compression and reconstruction and let $H$ be an orthogonal matrix chosen independently of the assignments. The storage encoder presents $W_0+D H^\top$ to the quantizer. The decoder returns
\begin{equation}
 \widetilde W_H=W_0+
 \big\{\mathcal Q(W_0+D H^\top)-W_0\big\}H .
 \label{eq:rotate}
\end{equation}
Without rounding this recovers $W$ exactly. The residual $D H^\top$ has the same singular values and Frobenius norm as $D$. For unit $q$ and desired unit carrier $v\ne q$, set $s=(q-v)/\|q-v\|_2$ and $H=I-2ss^\top$. This Householder reflection sends $q$ to $v$ and can be applied by one matrix--vector product and an outer product. For $v=q$ take $H=I$. The shared reference is required during encoding and reconstruction. Generation uses the reconstructed matrix alone.

\lead{Proposition 5 (sharp directional worst-case error).}
Write $E=\mathcal Q(W_0+D H^\top)-(W_0+D H^\top)$. Assume independent column constraints $d_C(E_{:j})\leq r_j$. For any fixed $H$ and nonzero codebook,
\begin{equation}
 \sup_E d_C\!\left((\widetilde W_H-W)q/\beta\right)
   =\beta^{-1}\sum_{j=1}^{p} r_j |(Hq)_j| .
 \label{eq:worst}
\end{equation}
Over orthogonal $H$, the minimum is $\min_j r_j/\beta$, attained by mapping $q$ to a coordinate of minimum budget.

\lead{Proof.}
The error in the response is $Ev/\beta$ with $v=Hq$. Subadditivity gives the upper bound. Choose any $z$ scaled so that $d_C(z)=1$ and set $E_{:j}=r_j\operatorname{sign}(v_j)z$ to attain it. The weighted sum is at least $\min_j r_j\|v\|_1\geq\min_j r_j$ for every unit $v$. A coordinate achieves equality. \hfill$\square$

With common column budgets the worst-case factor for a dense direction is $\|q\|_1$ relative to one coordinate. The result concerns a rectangular uncertainty set. Actual group scales can change with orientation. Under independent zero-mean column errors with identical covariance $\Sigma$, every unit carrier instead has $\mathbb E\|Ev\|_2^2=\operatorname{tr}(\Sigma)$. Thus the theorem predicts no universal improvement on a particular model. In finite precision any additional cast after the inverse must also be accounted for in Eq.~\eqref{eq:moment}.

\subsection{A simple source of directional attenuation}
Consider a reference coefficient already on a grid of step $s_0$. A perturbation of magnitude below $s_0/2$ vanishes under nearest rounding on that grid. In the ideal rank-one case $D=\beta y q^\top$, row $i$ vanishes whenever $\beta|y_i|\|q\|_\infty<s_0/2$. Mapping $q$ to one coordinate raises the peak magnitude at unchanged energy. Conversely, $s_0\lfloor x/s_0+U\rfloor$ with $U$ uniform on $[0,1)$ has expectation $x$ on an unclipped grid. This yields a separate intervention motivated by stochastic rounding \citep{croci}. The actual edits include a fitted component, and affine group scales may move. We test these mechanisms separately below.

\section{Editing the reconstructed models}\label{sec:execute}
\subsection{A paired test on new names}
We used three previously inspected storage cases per model to explore carrier widths and the direct readout. We then locked the design locally before scoring 48 additional panels with 264 new full names. We reused the city pool and the six held-out question forms. The four roster shapes $(N,K)$ were $(4,2)$, $(4,3)$, $(6,4)$ and $(8,5)$, where $K$ counts occupied sites. Each shape occurs in 12 panels. Before permuting employees, the site indices in A are
\[
 (1,2,2,2),\quad(1,2,2,3),\quad(1,2,2,3,4,4),\quad
 (1,2,2,3,4,5,5,5).
\]
History B swaps the first two assignments. History C sets the second entry in A to 1. The supplied request asks to move the employee at site 1 to an unused city. The policy requires a refusal in C. We separately test an absent source. We retain all draws and bypass English parsing to isolate storage and subsequent editing.

In the primary comparison we used the original unit Gaussian probe or a unit coordinate chosen by a seeded permutation before writing. Both writers kept the same $\beta$, keys, ridge fit and precision. We stored each entire projection using the original four-bit affine quantizer, then ran the same pursuit rule on the reconstructed BF16 weights. The uncompressed controls use the same readout. Both versions are also checked with the original rank-first decision rule. Two storage baselines retain the original dense writer and the rank-first rule on the reconstructed difference and site-row formats. A privileged comparison supplies the true sites and the correct action to the full-matrix dense condition. All accepted moves use the dual row of the reconstructed difference. We apply each accepted correction, then run greedy generation on all histories, including refusals.

A panel passes $D$ if it has the two valid executions and the justified refusal. A panel passes $M$ if it also generates the correct destination and stops for both movers. We use one held-out cued question per person per history, so the complete panel endpoint $A$ is $D$ plus 12, 18 or 24 correct strings. We report the 96 mover questions and the other 696 questions separately. The shorter prompt set and changed rosters preclude direct comparison to $J$ in Section~\ref{sec:primary}. We fixed two endpoints ($D,M$) per model for the contrast between coordinate and dense writing under full-matrix rounding. We used four paired exact two-sided McNemar tests with Holm adjustment and 20,000 paired bootstrap draws over panels within shape. We require a positive lower limit and adjusted $p<0.05$. Other comparisons in this section are descriptive.

\subsection{The same failure calls for different repairs}
Table~\ref{tab:post} shows the results after executing the edits. Before four-bit storage the two probes produce the same panel totals on both models. The mean Frobenius costs of the extra constraint are 0.880 and 0.896 for dense and coordinate probes on Qwen, and 3.754 and 3.647 on SmolLM2. They are comparable in scale but not exactly matched. The maximum absolute change on the fitted keys before BF16 casting was below $8\times10^{-10}$ in the coefficient calculations.

\begin{table}[htbp]
\caption{Outcomes after actual corrections. The inventory column counts exact multisets out of 144 states. $D$, $M$ and $A$ count panels out of 48 with correct actions, actions plus movers, and actions plus all answers. Movers and Others count correct individual strings out of 96 and 696, independent of action success. The oracle supplies the occupied set and authorization to the rounded dense matrix}\label{tab:post}
\centering\small\setlength{\tabcolsep}{2pt}
\begin{tabular*}{\linewidth}{@{\extracolsep{\fill}}lrrrrrr@{}}
\toprule
Writer and storage & Inventory & $D$ & $M$ & $A$ & Movers & Others\\
\midrule
\multicolumn{7}{l}{\textit{Qwen2.5-3B}}\\
Dense, BF16 & 144 & 48 & 43 & 26 & 91 & 624\\
Coordinate, BF16 & 144 & 48 & 43 & 26 & 91 & 626\\
Dense, full 4-bit & 144 & 48 & 43 & 25 & 91 & 623\\
Coordinate, full 4-bit & 144 & 48 & 43 & 25 & 91 & 620\\
Difference, 4-bit & 107 & 35 & 31 & 17 & 67 & 624\\
Site rows, 4-bit & 144 & 48 & 43 & 24 & 91 & 626\\
Dense, oracle & -- & 48 & 43 & 25 & 91 & 623\\
\midrule
\multicolumn{7}{l}{\textit{SmolLM2-135M}}\\
Dense, BF16 & 144 & 48 & 32 & 6 & 72 & 451\\
Coordinate, BF16 & 144 & 48 & 32 & 6 & 72 & 452\\
Dense, full 4-bit & 0 & 0 & 0 & 0 & 0 & 400\\
Coordinate, full 4-bit & 144 & 48 & 29 & 1 & 68 & 416\\
Difference, 4-bit & 102 & 33 & 22 & 2 & 52 & 450\\
Site rows, 4-bit & 144 & 48 & 32 & 5 & 72 & 446\\
Dense, oracle & -- & 48 & 31 & 2 & 69 & 420\\
\bottomrule
\end{tabular*}
\end{table}

\lead{Qwen.}
At four bits the original support procedure fails the three-decision endpoint on every panel for either probe. Direct pursuit on the same reconstructed weights recovers all 144 inventories for either probe. Both versions pass $D$ on all 48 panels and $M$ on the same 43 panels. Both paired differences are zero, with adjusted $p=1$. This is a ceiling for the decision comparison on these data. We see no added benefit from concentrating the probe on Qwen.

\lead{SmolLM2.}
The original support procedure again passes no full-matrix panel. Pursuit with a dense probe finds the correct site set in 49 states but recovers zero complete inventories. It executes none of the 96 valid moves and incorrectly executes nine ambiguous requests. The coordinate probe with pursuit restores all 144 inventories and all 48 decision panels. For $D$, the 48 wins give an adjusted $p=2.84\times10^{-14}$. The improvement on $M$ is 29 panels, or 60.4 percentage points (95\% interval 45.8 to 72.9, adjusted $p=1.12\times10^{-8}$). The corresponding counts in the four roster shapes are 6, 9, 7 and 7 of 12. Across the two backbones neither probe executes an absent-source request.

\lead{Limits of the improvement.}
Only one SmolLM2 coordinate panel meets $A$ after full-matrix rounding. Even supplying the correct decision and site identities to the rounded dense matrix yields only two. The row format achieves five, and passes $M$ on 32 panels. It exposes site identities but is much smaller. These are different resource and information constraints. This experiment supports a benefit over dense probing at a fixed full-matrix format on one model. It provides no general ranking of storage formats.

\subsection{How much of the count survives?}\label{sec:width}
\begin{figure}[htbp]
\centering
\includegraphics[width=119mm]{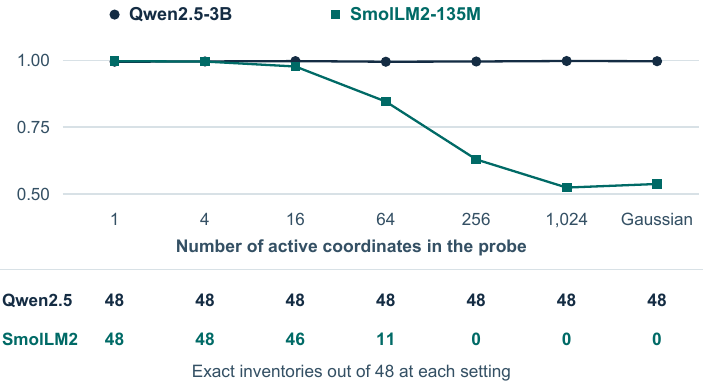}
\caption{Mean directional gain after full-matrix rounding on 48 first histories per model. The lower rows count exact inventories. The horizontal positions denote discrete conditions. The Gaussian probe uses all coordinates}\label{fig:width}
\end{figure}

We measure directional gain as $\langle g,Cm\rangle/\|Cm\|_2^2$ against the intended assignment, with $m$ used only for scoring. A value near one can coexist with errors orthogonal to $Cm$. Figure~\ref{fig:width} compares a single coordinate, nested sets of equally weighted positive entries and the original signed Gaussian unit probe. All use the same $\beta$ within a backbone. We used only history A for this sweep. The positive probes share a single permutation. The final Gaussian condition also changes signs and relative magnitudes.

On SmolLM2, widening the positive carrier from 1 to 1,024 columns reduces mean gain from 0.997 to 0.523 and exact inventories from 48 to zero. The original Gaussian probe retains a mean gain of 0.537. Across the seven Qwen settings the mean gain ranges from 0.995 to 0.998.

\lead{Fixed-grid intervention.}
To separate grid alignment from changes in group scales, we held the per-group steps at the absolute scales obtained by quantizing $W_0$, with a floor of $10^{-12}$. We rounded each BF16-derived difference on an unclipped grid centered at zero, then repeated with uniform random offsets shared across orientations. These are simulations of the response, without bit packing or generation. For dense SmolLM2, randomizing the offsets changes mean gain from 0.443 to 0.999 and restores all 48 inventories from zero. The coordinate probe already passes all 48 on the centered grid. For Qwen the dense mean gain falls to 0.112 on the centered grid and reaches 1.000 with random offsets. The corresponding coordinate gains are 1.000 and 1.000. This is consistent with attenuation of small writes to already quantized coefficients. Differences between the two checkpoints also include model architecture, dimension and $\beta$, so a comparison of the two model names alone cannot identify the cause.

A post hoc measurement of the two unedited projections helps interpret the grid simulation. We measured distance to the nearest lattice point after subtracting the affine offset and dividing by the signed step of the group, omitting any zero steps. On Qwen, 11.3\% of coefficients lie within 0.05 step of an integer. On SmolLM2 the corresponding fraction is 87.5\%. This measures the reference before a new edit. The group parameters of the edited matrix may differ.

\lead{Stochastic rounding at the same bit budget.}
After seeing the SmolLM2 result, we tested an alternative on the same 48 panels. For each full matrix we retained the original group scales and offsets, clipped normalized values to $[0,15]$, applied stochastic rounding, and packed eight codes per 32-bit word. The decoder uses the ordinary three arrays. We verified the packed indices on unpacking. The seeds 11939, 29389 and 51059 share thresholds between orientations within a history. The three runs reuse the panels. They give three sensitivity checks.

For each seed, both orientations recovered all 144 inventories and passed all 48 decision panels. The dense probe passed $M$ on 27, 25 and 24 panels, and the coordinate probe on 26, 26 and 24. This control rules out the necessity of a concentrated carrier on these records. Changing the rounding rule alone can restore the dense signal.

\subsection{How often can the verifier rule out a different inventory?}
We fixed $\epsilon=0.12$ before the 48-panel study. After scoring we audited $d_C(e)$ for each stored state using the intended counts. Separately, we checked the returned candidate using only $N$, the observed response and the dictionary. We required errors below 0.1199 and all lower bounds above 0.1201. Table~\ref{tab:cert} counts a certificate only when both the encoding promise and the candidate check pass. We never used the audit to suppress an action or remove a panel. This is a numerical evaluation of a conditional guarantee. We do not claim verified floating-point intervals or protection against corruption of the trusted error promise.

\begin{table}[htbp]
\caption{Numerical coverage of Proposition~4 on all 144 four-bit states per model. Promise counts states within the audited error budget. Candidate counts admissible pursuit outputs summing to the known total. Unique counts those passing all checks. Exact gives the independent inventory score}\label{tab:cert}
\centering\small\setlength{\tabcolsep}{2pt}
\begin{tabular*}{\linewidth}{@{\extracolsep{\fill}}llrrrr@{}}
\toprule
Model & Probe & Promise & Candidate & Unique & Exact\\
\midrule
Qwen2.5-3B & Dense & 144 & 144 & 110 & 144\\
 & Coordinate & 144 & 144 & 109 & 144\\
SmolLM2-135M & Dense & 0 & 0 & 0 & 0\\
 & Coordinate & 144 & 144 & 141 & 144\\
\bottomrule
\end{tabular*}
\end{table}

On SmolLM2 the coordinate construction passed the uniqueness check in 141 states. The three inconclusive cases still had the correct inventory. For Qwen, 110 dense states and 109 coordinate states are certified out of 144 each. Every certified readout across both backbones is correct. As a separate implementation check, we exhaustively enumerated 47,824 competing multisets across 80 small synthetic systems, including dictionaries with duplicate codes. The maximum positive discrepancy in the proposed lower bound was less than $5\times10^{-16}$ in double precision. These calculations check the derivation without altering any empirical decision.

\section{Can storage alone rescue an existing edit?}\label{sec:cycle}
Changing $q$ before enrollment changes the written matrix. We therefore ran a separate intervention that starts every storage condition from exactly the same dense-probe enrollment. We chose SmolLM2 after observing its failure on the preceding panels. The follow-up isolates a mechanism on this model.

\subsection{Same weights, matched reflections and a return trip}
We fixed a new design before scoring 32 additional panels, with eight panels per roster shape, 176 new names and the same language and city pools. Each initial history was enrolled once. The aligned reflection mapped the original $q$ to a coordinate $e_j$. Its control mapped $q$ to a dense random unit vector $z$ constrained by $q^\top z=q^\top e_j$. For this control, draw a Gaussian vector, project it onto $q^\perp$, normalize to $u$, and take $z=q_jq+\sqrt{1-q_j^2}\,u$. Both reflections move $q$ through the same angle. Both preserve the singular values of the unrounded difference. We did not match the Frobenius distance between the original and reflected difference. We cycled through eight public transform pairs, using each pair once per roster shape.

For both reflections we packed the complete matrix into 4-bit groups, saved and reloaded the three quantizer arrays and checked bitwise equality before applying the inverse. This requires the public transform choice and the unmodified reference. The largest relative inversion error in the floating-point transform before casting and packing was below $6\times10^{-8}$. Both packed tensor payloads used 497,664 bytes, excluding shared resources. The remaining controls were BF16, ordinary four-bit storage, stochastic rounding and site rows. Site rows used the original support procedure, while the other conditions used the same pursuit rule.

After the first correction we stored the resulting matrices for histories A and B a second time, then asked to move the new office's holder back. We evaluated all names after each request. For a successful cycle the writer must execute both outward moves, reject the ambiguous request in C for the right reason, and execute both returns. The second endpoint additionally requires four exact, terminated mover strings, two out and two back. An apparent return after a missed outward move earns no credit. We fixed two comparisons between the reflections with the same paired procedure and a separate two-test Holm family.

\subsection{Decisions survive more often than answers}
\begin{figure}[htbp]
\centering
\includegraphics[width=119mm]{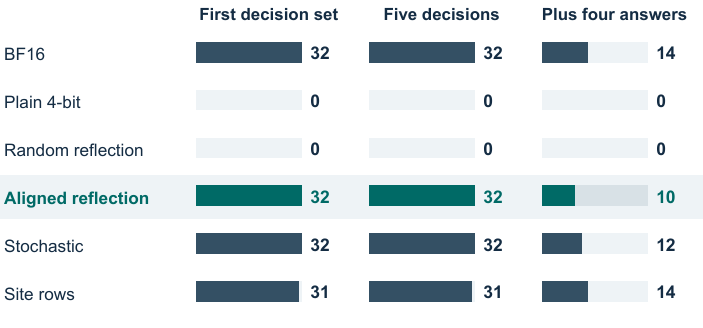}
\caption{Successive requirements on 32 new SmolLM2 panels. From left to right the criteria require the first three decisions, all five decisions, and all five plus four correct mover answers. Every condition starts from the same enrolled matrices}\label{fig:cycle}
\end{figure}

Figure~\ref{fig:cycle} and Table~\ref{tab:cycle} give the full comparison. Alignment recovered the exact inventory in 96 of 96 initial states. The matched reflection recovered none and incorrectly executed the ambiguous request in eight panels. The mean initial gain was 0.995 for alignment and 0.557 for its control, while the mean relative Frobenius reconstruction errors $\|\widetilde W-W\|_F/\|W-W_0\|_F$ were 0.506 and 0.518, respectively. A similar global error can accompany a large difference in the response used by the editor.

\begin{table}[htbp]
\caption{First and second storage on SmolLM2. First counts panels with all three decisions and the two outward mover answers. Cycle counts all five decisions. Movers adds all four mover answers. Everyone adds correct answers for every other person at every tested step. The last column counts unjustified moves in C. All denominators are 32}\label{tab:cycle}
\centering\small\setlength{\tabcolsep}{2pt}
\begin{tabular*}{\linewidth}{@{\extracolsep{\fill}}lrrrrr@{}}
\toprule
Storage & First & Cycle & Movers & Everyone & False moves\\
\midrule
BF16 & 21 & 32 & 14 & 5 & 0\\
Plain 4-bit & 0 & 0 & 0 & 0 & 10\\
Random reflection & 0 & 0 & 0 & 0 & 8\\
Aligned reflection & 21 & 32 & 10 & 0 & 0\\
Stochastic & 19 & 32 & 12 & 1 & 0\\
Site rows & 20 & 31 & 14 & 4 & 0\\
\bottomrule
\end{tabular*}
\end{table}

Alignment improved decision cycles by 100 percentage points over the random reflection (32 wins, adjusted $p=9.31\times10^{-10}$). The empirical interval degenerates at 100 points. This does not estimate a population success rate of one. For cycles with all four mover answers the difference was 31.25 points (10 wins, 22 ties, nominal 95\% interval 15.625 to 46.875 points, adjusted $p=0.00195$).

The comparisons with practical alternatives change the interpretation. Stochastic rounding also passed every decision cycle and returned all four mover strings in 12 panels. Site rows achieved 14 such panels with 1,736 to 4,340 bytes while exposing the site identities to the decoder. No aligned panel met the all-person criterion, compared with five BF16 panels. Across first requests, alignment produced 47 correct mover answers out of 64 and 281 correct answers to the 464 remaining questions, compared with 50 and 304 for BF16. Protecting the count response leaves other coefficients available to be distorted. We find a specific benefit over an angle-matched control, with no demonstrated advantage in overall answer quality over the simpler alternatives.

\section{Discussion}\label{sec:discussion}
\subsection{A test for a compressed editor}
The counterexample in Proposition~3 and the storage studies make distinct claims. The proof preserves logits exactly, conditional on the input span and rank. The practical quantizers preserve some complete strings and can change their logits. In both cases an answer test may miss a change in the next decision. This motivates evaluating the following operations on the same panels.

\lead{Check the readout.}
Test which values occur and how many assignments each value represents. Record an invalid measurement separately from a correct refusal. The Qwen results show why declaring information lost after the first readout fails can be misleading.

\lead{Execute the request.}
Use the same old and new locations across histories that require actions and refusals. Report both mover answers and the other answers. A system can reject every request, preserve many unchanged answers and still fail the purpose of the update.

\lead{Store the result again.}
A return request tests whether the first edit left a useful state for another one. Require the outward and return actions even if the final answer is correct. Otherwise a writer that never moved anyone could receive credit for restoring the original city.

\subsection{What the results imply for storage design}
An editor with control over a reference and the storage mapping can direct a selected response into a single column. The bound concerns that response alone. When the deployed rounding rule is fixed, the reflection offers an option that requires no retraining or enrollment prompts. When the rounding rule can change, stochastic rounding is a strong alternative. When storing site identities is acceptable, quantized rows were much smaller here and retained more complete answers on the return task. An explicit roster is simpler still and could resolve requests by name after a merge. A fair systems comparison would charge for the common reference, transformations, side information and runtime. We count tensor payloads only and make no throughput claim.

\subsection{Limits and scope}
The construction assumes control of enrollment, a public codebook, a designated response direction and an intact reference. It does not locate arbitrary facts acquired in pretraining. New records have four to eight people and two to five occupied sites. Every city is a single token with leading space. The named persons are synthetic and the evaluation reuses the city pool and wording families. The two backbones share the protocol. The numerical comparisons are conditional on these choices and do not support estimates over model families.

The initial English reader requires labeled training. Later studies use supplied fields and a fixed answer cue. The issuer of a uniqueness guarantee must know the total and bound the error, which can require trusted information at storage time. Pursuit and the verification scan the entire vocabulary, and the sufficient test can be inconclusive. The reflection reuses public choices across panels, so its performance on arbitrary directions is unknown. Misleading counts could authorize moves of several people. The tests provide no privacy or adversarial security guarantee.

\section{Conclusion}
For the same anonymous correction, a correct answer, a valid decision and a successful subsequent update are distinct outcomes. A direct readout resolved the apparent loss of editability on Qwen. On SmolLM2 a concentrated response, a storage-only reflection and stochastic rounding each restored decision accuracy under the conditions tested. The matched reflection experiment isolates a role for the chosen direction, while the stochastic control shows that it is one of several remedies. The remaining failures on complete answers make preserving the association coefficients alongside the decision statistic an open problem.

\backmatter
\section*{Supplementary information}
Online Resource 1 contains synthetic panels, design records, reader parameters, predictions, numerical diagnostics, figure scripts and an offline verification program. The new development series includes the readout audit, stochastic rounding control, storage reflections and both legs of the return experiment.

\section*{Statements and Declarations}
\lead{Funding.} This work received no external funding.
\lead{Competing interests.} The author declares no competing interests.
\lead{Author contributions.} Dekun Yang is the sole author and is responsible for the study design, computational experiments, interpretation of results and manuscript. Computational assistance is described in Section~\ref{sec:assistance}.
\lead{Ethics approval and consent.} The study uses synthetic assignments and model outputs. It involves no human participants or animal experiments. Consent to participate and consent for publication of participant data are inapplicable.
\lead{Data availability.} The generated cases, archived outputs and aggregate results supporting the analyses are included in Online Resource 1. The pretrained checkpoints and full copies of their output projections are excluded. Online Resource 1 identifies the exact public model revisions and lists the hashes of all twelve required checkpoint and configuration files.
\lead{Code availability.} Online Resource 1 includes the writing, evaluation and analysis programs. Recomputing the reported summaries requires Python and NumPy. Regenerating model outputs additionally requires the external model files and the specified inference environment.

\end{document}